\documentclass[11pt]{article}
\usepackage[T1]{fontenc}
\usepackage[utf8]{inputenc}
\usepackage{lmodern,microtype}
\usepackage[margin=1in]{geometry}
\usepackage{amsmath,amssymb}
\usepackage{flafter}
\usepackage{placeins}
\usepackage{graphicx,booktabs,tabularx,array,fancyvrb}
\usepackage[font=small,labelfont=bf]{caption}
\usepackage{subcaption}
\usepackage[numbers,sort&compress]{natbib}
\usepackage{tikz}
\usetikzlibrary{arrows.meta,positioning}
\usepackage{url}
\usepackage[colorlinks=true,linkcolor=blue!60!black,citecolor=blue!60!black,urlcolor=blue!60!black]{hyperref}
\graphicspath{{figures/}}
\newcolumntype{Y}{>{\raggedright\arraybackslash}X}
\newcommand{\task}[1]{\texttt{#1}}
\fvset{fontsize=\small,frame=single}

\newcommand{\twofig}[6]{%
\begin{figure}[!htbp]
  \centering
  \begin{subfigure}{0.49\textwidth}\includegraphics[width=\linewidth]{#1}\caption{#2}\end{subfigure}\hfill
  \begin{subfigure}{0.49\textwidth}\includegraphics[width=\linewidth]{#3}\caption{#4}\end{subfigure}
  \caption{#5}\label{#6}
\end{figure}}
\newcommand{\fourfig}[9]{%
\begin{figure}[!htbp]
  \centering
  \begin{subfigure}{0.49\textwidth}\includegraphics[width=\linewidth]{#1}\caption{#2}\end{subfigure}\hfill
  \begin{subfigure}{0.49\textwidth}\includegraphics[width=\linewidth]{#3}\caption{#4}\end{subfigure}\\[4pt]
  \begin{subfigure}{0.49\textwidth}\includegraphics[width=\linewidth]{#5}\caption{#6}\end{subfigure}\hfill
  \begin{subfigure}{0.49\textwidth}\includegraphics[width=\linewidth]{#7}\caption{#8}\end{subfigure}
  \caption{#9}
\end{figure}}

\title{\textbf{Auxiliary Tasks for Mitigating Shortcut Learning\\ in Autoregressive and Diffusion Language Models}}
\author{%
  \begin{tabular}[t]{@{}c@{}}
    Demian Pavlyshenko\\
    {\footnotesize Student, Johannes Kepler University}\\
    {\footnotesize Linz, Austria}\\
    {\footnotesize\texttt{demkolviv@gmail.com}}\\
    \href{https://www.linkedin.com/in/demian-pavl/}{\footnotesize\texttt{linkedin.com/in/demian-pavl}}
  \end{tabular}\hspace{2em}%
  \begin{tabular}[t]{@{}c@{}}
    Bohdan Pavlyshenko\\
    {\footnotesize Ivan Franko National University of Lviv}\\
    {\footnotesize Lviv, Ukraine}\\
    {\footnotesize\texttt{bohdan.pavlyshenko@lnu.edu.ua}}\\
    \href{https://www.linkedin.com/in/bpavlyshenko/}{\footnotesize\texttt{linkedin.com/in/bpavlyshenko}}
  \end{tabular}}
\date{}

\begin{document}
\maketitle

\begin{abstract}
\noindent We use auxiliary tasks to reduce shortcut learning when small transformer language models are trained from
scratch. We compare a GPT model with a masked diffusion model (LLaDA) on the first task of the bAbI dataset. A rule that
copies the last location mentioned in the context is correct for close to 50\% of the test questions, and models that
stop near this level mostly follow it. Without auxiliary tasks, GPT models with 0.36--2.14 million parameters stayed at
45--49\% accuracy. LLaDA models with 0.66 and 1.05 million parameters reached 99.7\%, whereas a smaller LLaDA model
(0.45 million parameters) stayed at about 52\%. In our runs, LLaDA already solved the task without shortcut learning at a model size similar to or even smaller than those of the GPT models that still failed. The auxiliary tasks are an intermediate graph
representation of the context that keeps only the latest location of each person, and the prediction of the answer from
this graph. They raised GPT accuracy up to 100\%, and that of LLaDA with 0.45 million parameters from 51.6\% to 91.4\%.
The results are obtained on one simple synthetic task and should be read as evidence for hypotheses, not as general
laws.

In our experiments, LLaDA already solved the task without shortcut learning at the same and even a smaller model size than that of the GPT models that still failed.

\end{abstract}

\section{Introduction}
Shortcut learning is a phenomenon in which a model learns superficial statistical patterns or spurious correlations of
its training data instead of the underlying rules, semantic relations or reasoning mechanisms that solve the
task~\citep{geirhos2020}. Shortcuts can lower the training loss and give high accuracy on in-distribution data, yet
generalize poorly when the statistics of the input change. In natural language processing the phenomenon is well
documented: inference models exploit annotation artefacts of the hypotheses~\citep{gururangan2018} and lexical-overlap
heuristics~\citep{mccoy2019}, argument-comprehension models exploit cue words~\citep{niven2019}, reading-comprehension
models are misled by a single distractor sentence~\citep{jia2017}, and both fine-tuned and generative large language
models rely on spurious feature--label correlations~\citep{du2023,du2024cacm,sun2024}.

\begin{figure}[!htbp]
  \centering
  \includegraphics[width=0.62\textwidth]{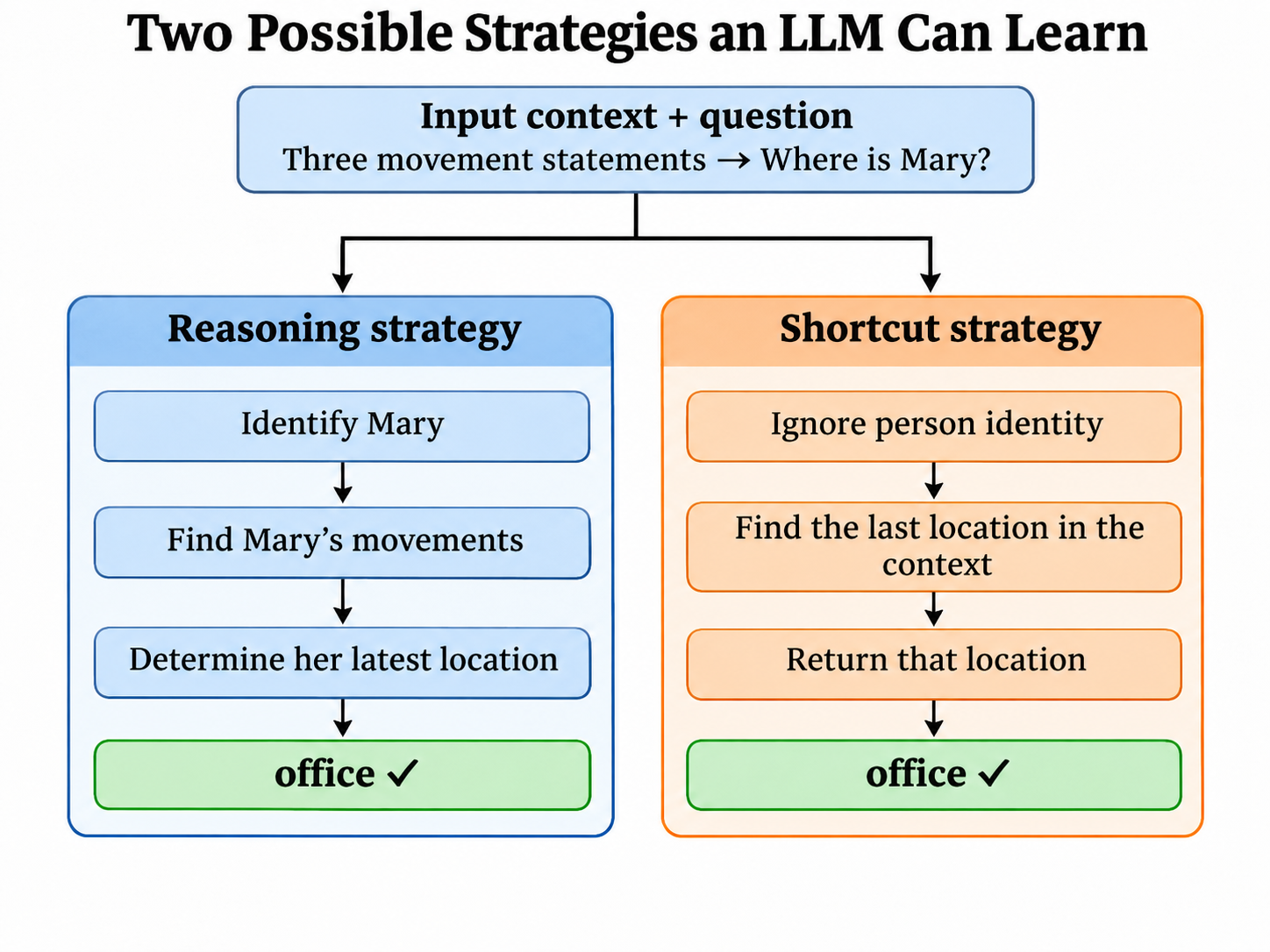}
  \caption{Two strategies that a language model can learn. Both answer this example correctly. The shortcut fails as
  soon as the last statement of the context concerns another person.}
  \label{fig:strategies}
\end{figure}

Consider a training example from the first task of the bAbI dataset~\citep{weston2015,babirepo}:
\begin{Verbatim}
Mary moved to the kitchen.
John went to the garden.
Mary travelled to the office.

Question: Where is Mary?        Answer: office
\end{Verbatim}
Each sample of this dataset consists of a context, i.e.\ a sequence of statements about persons moving between
locations, a question and an answer. Throughout the paper, the word \emph{context} denotes the context of training and
test samples of the bAbI dataset. The intended strategy identifies Mary, finds her movements and returns the latest one.
A shortcut strategy returns the last location in the context without reading who is asked about. On this example both
give the correct answer (Figure~\ref{fig:strategies}), so the example does not tell them apart.

Table~\ref{tab:why} lists factors that favour shortcuts. Adding training samples does not necessarily help if the new
samples reinforce the same shortcut.

\begin{table}[!htbp]
\centering\small
\begin{tabularx}{\textwidth}{@{}lY@{}}
\toprule
Factor & Explanation \\
\midrule
Dataset bias & Irrelevant features are correlated with correct answers. \\
Optimization bias & Simple statistical patterns may be learned earlier than complex relations. \\
Insufficient diversity & Training examples do not separate correct reasoning from shortcuts. \\
Redundancy & Many samples contain essentially the same statistical patterns. \\
Training objective & Predicting the correct token does not require the intended reasoning process. \\
Architectural bias & Different architectures may favour different computational strategies. \\
Memorization & The model remembers particular combinations instead of general rules. \\
\bottomrule
\end{tabularx}
\caption{Why language models learn shortcuts.}\label{tab:why}
\end{table}

Table~\ref{tab:methods} lists common countermeasures. In this paper we study one of them, auxiliary tasks that introduce
a structured intermediate representation.

\begin{table}[!htbp]
\centering\small
\begin{tabularx}{\textwidth}{@{}lY@{}}
\toprule
Method & Main idea \\
\midrule
Data augmentation & Generate diverse examples that weaken shortcut correlations. \\
Counterfactual augmentation & Change the causal or irrelevant features and keep labels consistent. \\
Auxiliary tasks & Encourage meaningful intermediate representations. \\
Structured reasoning & Introduce graph, symbolic or state-based representations. \\
Contrastive learning & Encourage consistent representations of equivalent inputs. \\
Adversarial training & Add examples on which shortcut strategies fail. \\
Architectural modifications & Use inductive biases that favour robust reasoning. \\
Curriculum learning & Control the order and complexity of training examples. \\
\bottomrule
\end{tabularx}
\caption{Methods to mitigate shortcut learning.}\label{tab:methods}
\end{table}

Autoregressive and diffusion language models differ in ways that may matter for shortcuts
(Table~\ref{tab:gptdiff}). This motivates the hypothesis that \emph{masked diffusion language models are more robust to
spurious correlations than autoregressive language models under comparable training conditions}. Our experiments give
initial evidence about this hypothesis; they do not settle it.

\begin{table}[!htbp]
\centering\small
\begin{tabular}{@{}lll@{}}
\toprule
Property & GPT & Masked diffusion LM \\
\midrule
Attention & causal & bidirectional \\
Generation & sequential & iterative denoising \\
Training objective & next-token prediction & masked-token reconstruction \\
Context processing & left-to-right dependencies & dependencies in both directions \\
Possible shortcuts & sequential and positional patterns & co-occurrence and reconstruction patterns \\
\bottomrule
\end{tabular}
\caption{Shortcut-relevant differences between GPT and masked diffusion language models.}\label{tab:gptdiff}
\end{table}

Our contributions are: (i) graph-based auxiliary tasks for state tracking in bAbI contexts; (ii) a comparison of GPT and
LLaDA models of several sizes, trained from scratch with and without these tasks and tested on the same data; (iii) the
detection of the shortcut behind the accuracy plateau with an explicit shortcut rule; (iv) a description and discussion of the
plateau-and-rise dynamics of the loss and accuracy curves; and (v) a measurement of how well the trained models produce
the intermediate graph.

The paper is organized as follows. Section~\ref{sec:related} reviews shortcut learning, auxiliary tasks, autoregressive
and diffusion language models and the bAbI dataset. Section~\ref{sec:method} introduces the auxiliary tasks with the
intermediate graph representation and the construction of the auxiliary datasets. Section~\ref{sec:setup} describes the
initial dataset, the training sets, the training pipelines of GPT and LLaDA and the evaluation protocol. Section~\ref{sec:results} presents and discusses the results,
and Section~\ref{sec:conclusion} concludes.

\section{Related Work}\label{sec:related}
\subsection{Shortcut learning}
\citet{geirhos2020} describe shortcuts as decision rules that work on the training distribution but fail under a shift.
In natural language inference, hypothesis-only classifiers succeed because of annotation artefacts~\citep{gururangan2018},
and models adopt lexical-overlap and syntactic heuristics~\citep{mccoy2019}. On argument reasoning, the performance of
BERT was explained by statistical cues and disappeared on an adversarial version of the data~\citep{niven2019}; in reading
comprehension, an added distractor sentence can break models~\citep{jia2017}. \citet{du2023} analyse correlations
between individual words and labels and down-weight biased examples. \citet{du2024cacm} review shortcut learning of
large language models in natural language understanding, and \citet{sun2024} show that generative large language models
also exhibit shortcut behaviour and propose a framework to mitigate it. \citet{kawata2025} show for a one-layer
transformer that the diversity of the training distribution can decide whether it learns a positional shortcut or a
generalizing mechanism. Why networks prefer shortcuts is studied as simplicity bias~\citep{shah2020}, and as gradient
starvation, where a feature that already lowers the cross-entropy loss suppresses the gradient for other
features~\citep{pezeshki2021}.

\subsection{Auxiliary tasks and intermediate representations}
Multitask learning can improve generalization because related tasks act as an inductive bias~\citep{caruana1997}.
Training language models to write intermediate computations into a scratchpad improves multi-step
tasks~\citep{nye2021}. Data augmentation~\citep{wei2019,feng2021} and counterfactual augmentation~\citep{kaushik2020}
change the training distribution; our auxiliary tasks instead add supervision on a representation of the state.

\subsection{Abrupt learning transitions}
Long plateaus followed by sudden improvements are known as grokking when they appear after the training loss has already
fallen~\citep{power2022}. Progress-measure analysis of small transformers shows that the mechanism can be built gradually
while the loss changes little~\citep{nanda2023}, and a sharp rise in in-context learning has been linked to the
formation of induction heads~\citep{olsson2022}. We use these works only to frame hypotheses about our curves.

\subsection{Autoregressive GPT models}
\begin{figure}[!htbp]
  \centering
  \includegraphics[width=0.55\textwidth]{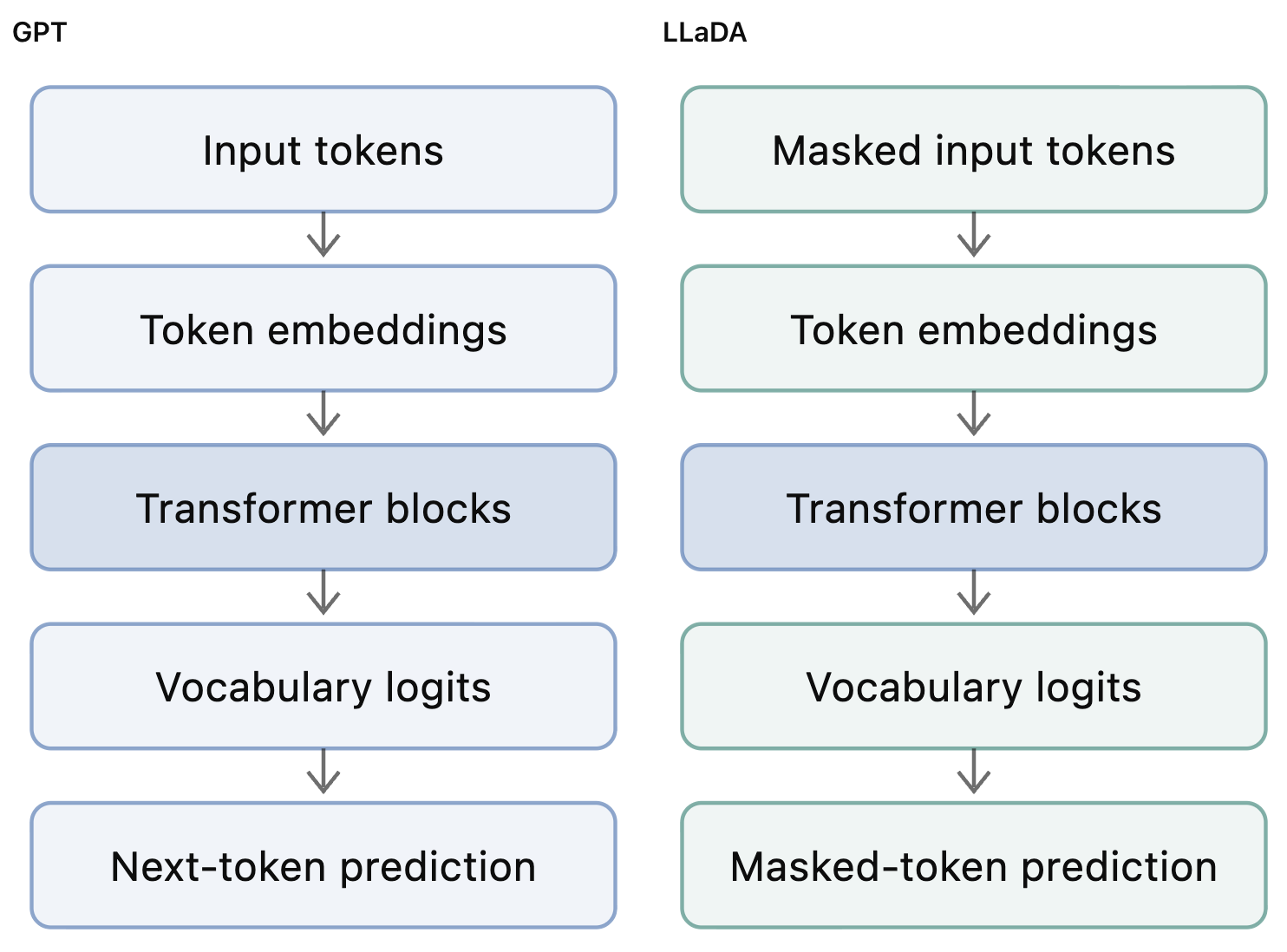}
  \caption{Processing in GPT (left) and LLaDA (right). The models share embeddings, transformer blocks and the
  projection to vocabulary logits; they differ in the input (complete vs.\ partially masked tokens), the attention mask
  and the prediction target (next token vs.\ masked tokens).}\label{fig:arch}
\end{figure}

Generative pre-trained transformers (GPT) are decoder-only transformers~\citep{vaswani2017} trained to predict the next
token from the tokens before it~\citep{radford2018,radford2019,brown2020}. A causal attention mask prevents every
position from attending to later positions, so the model processes the text from left to right, and generation is
sequential: each new token is sampled from the predicted distribution and appended to the input. The architecture
consists of the following components:
\begin{itemize}\setlength\itemsep{0pt}
\item tokenization and token embeddings;
\item positional information, as learned position embeddings in GPT-2 or rotary embeddings in later models;
\item multi-head self-attention;
\item feed-forward networks;
\item residual connections and normalization;
\item an output projection to the logits of the vocabulary;
\item a cross-entropy loss on the predicted tokens.
\end{itemize}
The same components appear in masked diffusion language models such as LLaDA~\citep{nie2025}. LLaDA and GPT are
therefore architecturally similar: both are transformers over discrete tokens and differ mainly in the training
objective, the attention mask and the generation process (Figure~\ref{fig:arch}). This similarity makes it possible to
compare the two paradigms at a similar number of layers, heads and hidden sizes.

\subsection{Diffusion language models}
Masked and discrete diffusion models generate text by reconstructing corrupted
tokens~\citep{sahoo2024,lou2024}. In the forward process, tokens are replaced by a mask token with a probability that
grows with a noise level; the model learns the reverse process, predicting the original tokens at all masked positions
at once with bidirectional attention. Generation starts from a fully masked sequence and fills it in over several
steps. LLaDA (Large Language Diffusion with mAsking) scales this approach to a competitive 8B model~\citep{nie2025}.
Discrete diffusion has been reported to do better than autoregressive models on some planning problems~\citep{ye2025}
and when limited data are repeated many times~\citep{prabhudesai2025}. A recent layer-wise analysis reports reduced
recency bias and more hierarchical representations in a natively diffusion-trained model than in autoregressive
ones~\citep{goel2026}. This is relevant to our hypothesis, although it does not establish robustness to shortcuts on
bAbI.

\subsection{The bAbI dataset}\label{sec:babi}
The bAbI dataset was introduced as a set of 20 prerequisite toy tasks for question answering, each testing one skill such
as single or multiple supporting facts, counting, negation or path finding~\citep{weston2015}. The samples are generated
by a simulation of persons and objects in a small world, which makes the correct answer known and the tasks controllable.
The generation code and the data are distributed in the official repository~\citep{babirepo}.
he archive with the bAbI dataset is available at~\citep{babidata} and contains
English versions with 1{,}000 and 10{,}000 training questions per task. The original paper reports 50\% accuracy for an LSTM on the first task
with 1{,}000 training examples, while memory networks solve it~\citep{weston2015}. Architectures with explicit memory,
such as End-to-End Memory Networks~\citep{sukhbaatar2015}, Dynamic Memory Networks~\citep{kumar2016} and Recurrent Entity
Networks~\citep{henaff2017}, and the Universal Transformer~\citep{dehghani2019} perform well on many of the tasks. The
benchmark also has artefacts: models that see only the passage or only the question can do surprisingly
well~\citep{kaushik2018}, and Dyna-bAbI was proposed to generate more diverse and compositional variants of the
tasks~\citep{tamari2021}. BABILong embeds bAbI samples into long texts; on the first task without distractor text
\citet{kuratov2024} report 54\% for Llama-2-7B-32K and 52\% for LongChat-7B, although many other prompted models score
far higher. More generally, \citet{kim2023} find that the ability of language models to track the state of entities
depends strongly on their training. We hypothesize that plateaus near 50\% can reflect the last-location shortcut. We
test this for our own models (Section~\ref{sec:diag}), not for the published ones.

\section{Method: Graph-Based Auxiliary Tasks}\label{sec:method}
We apply the method to the first task of the bAbI dataset (Section~\ref{sec:babi}); the data themselves are described in
Section~\ref{sec:initial}. The method consists of an intermediate graph representation of the context, two auxiliary
tasks built on it, and datasets in which these tasks are mixed with the target task.

\subsection{Graph representation of the context}\label{sec:graph}
The context is represented as a graph between two sets of entities, persons and places, with one edge from each person
to their latest place; outdated facts are omitted. For the first bAbI task this graph is bipartite. It is the simplest
case of a multipartite graph, which would also hold further entity types, such as objects, in richer tasks. We write one
edge per line, ordered by the time of the latest move:
\begin{Verbatim}
Sandra moved to the garden.               Sandra -> office.
Mary went back to the garden.             Daniel -> office.
Sandra went to the office.        ==>     John -> bedroom.
Daniel travelled to the office.           Mary -> kitchen.
John went back to the bedroom.
Mary journeyed to the kitchen.
\end{Verbatim}
The edges \task{Sandra -> garden} and \task{Mary -> garden} are omitted. The graph is computed from the context by a
deterministic rule (Section~\ref{sec:data}) and is never shown to the model at test time.

\subsection{Auxiliary learning tasks}\label{sec:aux}
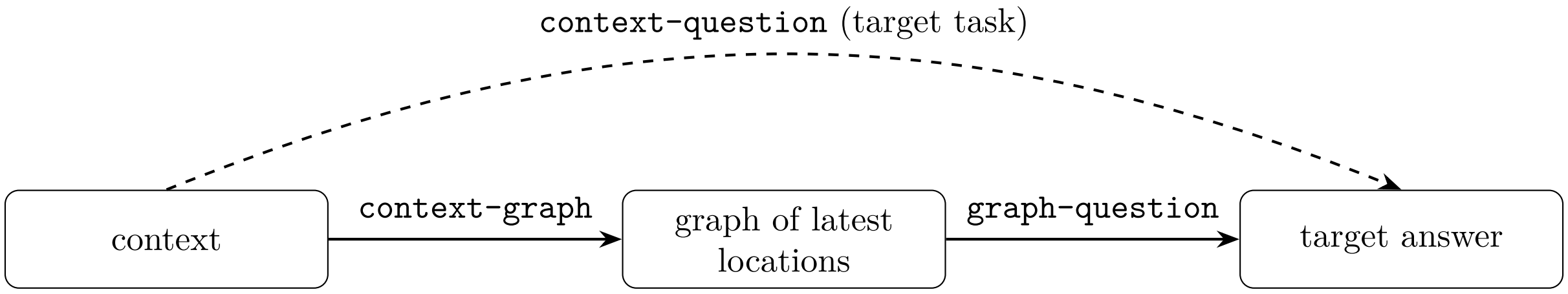
\begin{figure}[!htbp]
\centering
\begin{tikzpicture}[font=\small, node distance=30mm,
  box/.style={draw,rounded corners,align=center,minimum width=33mm,minimum height=10mm},
  arr/.style={-{Stealth},thick}]
  \node[box] (ctx) {context};
  \node[box,right=of ctx] (graph) {graph of latest\\ locations};
  \node[box,right=of graph] (ans) {target answer};
  \draw[arr] (ctx) -- node[above]{\task{context-graph}} (graph);
  \draw[arr] (graph) -- node[above]{\task{graph-question}} (ans);
  \draw[arr,dashed] (ctx.north) to[bend left=22] node[above]{\task{context-question} (target task)} (ans.north);
\end{tikzpicture}
\caption{The target task (dashed) and the two auxiliary tasks. Every arrow with a task name is a set of training
examples. At test time the model answers directly from the context and does not have to write the graph.}
\label{fig:tasks}
\end{figure}

\paragraph{Intermediate targets.}
We decompose the target task into two intermediate tasks (Figure~\ref{fig:tasks}):
\begin{itemize}\setlength\itemsep{0pt}
\item \task{context-graph}: given the context, generate the graph of latest locations;
\item \task{graph-question}: given the graph instead of the context, answer the question;
\item \task{context-question}: the target task, given the context, answer the question.
\end{itemize}

\paragraph{How the intermediate targets can improve the main target.}
The target task requires \emph{state tracking} (which move of a person is the latest) and \emph{lookup} (reading the
place of the asked person). With the target task only, both must be learned from a single location per example, and the
shortcut ``copy the last location'' already explains more than half of the answers. The intermediate targets change the
training signal in three ways. First, \task{context-graph} supervises the latest location of \emph{every} person in the
context, on average about three facts per sample instead of one, and it cannot be solved by copying the last location,
because the graph also contains the persons who did not move last. Second, \task{graph-question} isolates lookup: the
graph contains no outdated facts, so the model only has to find the line of the asked person. Third, the three tasks share
the same parameters, so a mechanism learned for one of them, such as attending to the statements of a given person, is
available for the others. The composition \task{context-graph} followed by \task{graph-question} is a correct solution
of the target task, and the auxiliary tasks teach both of its steps explicitly.

\subsection{Auxiliary tasks in the two paradigms}
How well this works can depend on the modelling paradigm. An autoregressive model receives the auxiliary signal as
explicit intermediate steps predicted left to right: each line of the graph is conditioned on the lines before it.
A diffusion model reconstructs randomly masked parts of the graph, so any subset of the graph can be the object of
prediction, given any other subset. Diffusion models may additionally benefit from structure-aware masking,
consistency regularization and supervision of intermediate denoising states. Of these options our experiments use only
the plain random masking of the graph.

\subsection{Construction of the auxiliary datasets}\label{sec:data}
\paragraph{Construction of the graph.}
Every statement of the bAbI task follows the template \task{<person> <verb phrase> the <place>.} The graph is built in
three steps: (1) each statement is parsed into a pair (person, place); (2) the statements are read in order, and a table
from person to (place, position of the statement) is updated, so that a later move of a person overwrites the earlier
one; (3) the persons are sorted by the position of their latest move, and one line \task{<Person> -> <place>.} is written
for each. By construction, the answer to every question equals the place of the asked person in the
graph, which we checked for all samples. The persons in the graph are ordered by time, so the last line always
belongs to the person who moved last. As a consequence, the last line of the graph gives the same answer as the
last-location shortcut.

\paragraph{Construction of the Auxiliary Training Dataset.}
From the 10{,}000 training samples we build three subsets of 10{,}000 samples each. In \task{context-question} the samples
are copied unchanged. In \task{context-graph} the context is unchanged, the question is replaced by the fixed text
\emph{``What is the graph representation of the context?''} and the answer is the graph. In \task{graph-question} the
context is replaced by the graph, and the question and answer are unchanged. Every sample carries the name of its task.
The three subsets are concatenated and shuffled into one file of 30{,}000 samples (Table~\ref{tab:data}, Section~\ref{sec:splits}).

\section{Experimental Setup}\label{sec:setup}
\subsection{Initial bAbI dataset}\label{sec:initial}
We use the first task of bAbI, \emph{single supporting fact}, in its 10k English version~\citep{weston2015,babirepo,babidata};
the other tasks are not used. The training file contains 2{,}000 and the test file 200 sequences of ten statements, with a
question after every second statement. We turn every question into one sample (\task{context}, \task{question},
\task{answer}), where the context holds all statements of the sequence up to the question; the supporting-fact index given
in the files is not used. This gives the \emph{initial bAbI dataset} of 10{,}000 training and 1{,}000 test samples with
2, 4, 6, 8 or 10 statements (6 on average; 13--77 tokens, 42 on average), four persons, six locations and five verb
phrases (\emph{went to}, \emph{journeyed to}, \emph{travelled to}, \emph{went back to}, \emph{moved to}). Random guessing
scores 16.7\%. The test set is the same for all experiments and has 200 samples of each length. Its 1{,}000 samples have
999 distinct contexts, and sixteen of its (context, question) pairs also occur in the training set.

\paragraph{What a shortcut can achieve.}
Table~\ref{tab:rules} shows the test accuracy of simple rules. Copying the location of the last statement gives an
accuracy of approximately 50\% on both the test and the training sets, close to the plateau observed for many of our models. The correct rule
scores 100\%.
\begin{table}[!htbp]
\centering\small
\begin{tabular}{@{}lr@{}}
\toprule
Rule & Test accuracy (\%) \\
\midrule
Location in the first statement & 24.2 \\
Location in the second-to-last statement & 37.3 \\
First location of the asked person & 39.6 \\
Location in the last statement (shortcut) & 52.7 \\
Latest location of the asked person (correct rule) & 100.0 \\
\bottomrule
\end{tabular}
\caption{Accuracy of hand-written rules on the test set.}\label{tab:rules}
\end{table}

\subsection{Training sets and validation split}\label{sec:splits}
Table~\ref{tab:data} lists the two training sets used in the experiments. Ten percent of
every training file is held out for validation, and samples with an identical context stay on the same side, so that a
validation context is not seen in another task during training. This gives 9{,}000/1{,}000 training/validation samples
for the initial dataset and 27{,}000/3{,}000 for the dataset incorporating auxiliary tasks. The test set contains only the target
task, so the auxiliary tasks can help only through what the model learns from them.
\begin{table}[!htbp]
\centering\small
\begin{tabular}{@{}llrr@{}}
\toprule
Training set & Tasks & Samples & Train / validation \\
\midrule
initial bAbI dataset & \task{context-question} & 10{,}000 & 9{,}000 / 1{,}000 \\
with auxiliary tasks & \task{context-question}, & 30{,}000 & 27{,}000 / 3{,}000 \\
 & \task{context-graph}, \task{graph-question} & & \\
\bottomrule
\end{tabular}
\caption{Training sets. The test set (1{,}000 samples of \task{context-question}) is the same for both.}\label{tab:data}
\end{table}

\subsection{GPT and LLaDA training pipelines}\label{sec:pipelines}
\paragraph{Common setup.}
Both models are trained from scratch with a word-level vocabulary: words, punctuation marks and line breaks are tokens.
The vocabulary has 29--30 tokens for the initial dataset and 36--37 when graph answers are present, including special
tokens. A training sequence is the prompt \task{<bos> context Question: q Answer:} followed by the answer. In both
pipelines only the answer is a prediction target, and the prompt is never masked or predicted. There is no pretraining:
training starts directly with supervised fine-tuning on the answers. All runs use batch size 128, learning rate
$10^{-4}$, 100 epochs and random seed 42 (Table~\ref{tab:hyper}). Every model is evaluated on the same 1{,}000 test
questions.

\paragraph{GPT pipeline.} The model is the GPT-2 implementation of the \texttt{transformers} library with causal
attention, learned position embeddings, layer normalization, GELU activations and dropout 0.1. It reads the prompt and
predicts the answer tokens and an end token from left to right, with the usual next-token cross-entropy loss. We use
AdamW with a constant learning rate and gradient clipping at 1.0. Answers are decoded greedily.

\paragraph{LLaDA pipeline.} The model is LLaDA from the \texttt{dLLM} library~\citep{dllm} with bidirectional attention,
rotary position embeddings, RMS normalization, SiLU activations and no dropout, trained with the masked diffusion
trainer of this library. The answer is a block of fixed length, padded with end tokens: 2 positions for the initial
dataset and 24 when graph answers are present. For every training example a noise level is drawn uniformly between a
small positive number and one, and every token of the answer block is independently replaced by a mask token with a
probability equal to this noise level. The model must reconstruct the original tokens at the masked positions using the
unmasked prompt and the unmasked part of the answer. The loss is the cross-entropy at the masked positions, weighted
inversely to the noise level so that the objective matches the likelihood bound of masked diffusion, and it is
normalized by the number of tokens that can be masked. We use AdamW with a cosine schedule with 5\% warm-up and weight
decay 0.01. At inference the answer block starts fully masked and is filled in as many steps as it has positions, one
token per step, always taking the most confident prediction first, with temperature zero.

For \task{context-graph} the masked block is the graph itself, so one context yields many reconstruction problems: a
place given a person, a person given a place, or a line given the other lines. For \task{graph-question} the graph is
part of the prompt and only the answer is masked. The losses reported for LLaDA are those logged by the training
pipeline; because of the weighting and the padded block they are not comparable in magnitude with the GPT
cross-entropy.

\begin{table}[!htbp]
\centering\small
\begin{tabular}{@{}lll@{}}
\toprule
 & GPT & LLaDA \\
\midrule
Implementation & GPT-2, \texttt{transformers} & LLaDA, \texttt{dLLM} \\
Attention & causal & bidirectional \\
Position encoding & learned & rotary \\
Normalization / activation & LayerNorm / GELU & RMSNorm / SiLU \\
Dropout & 0.1 & 0 \\
Training target & answer tokens, next-token & masked answer tokens \\
Optimizer & AdamW & AdamW, weight decay 0.01 \\
Learning rate & $10^{-4}$, constant & $10^{-4}$, cosine, 5\% warm-up \\
Batch size / epochs / seed & 128 / 100 / 42 & 128 / 100 / 42 \\
Decoding & greedy, left to right & 1 token per step, most confident first \\
\bottomrule
\end{tabular}
\caption{Training configuration of the two pipelines.}\label{tab:hyper}
\end{table}

\subsection{Evaluation}\label{sec:eval}
We report exact-match accuracy on the common test set and, separately, on the validation samples of each question task
(\task{context-question}, \task{graph-question}). For \task{context-graph} the training pipeline records loss; its
exact-match accuracy was measured afterwards on the test contexts with the saved models
(Section~\ref{sec:explain}). All numbers are from the last training epoch and one random seed.

\section{Results and Discussion}\label{sec:results}
\subsection{GPT}
We first describe GPT with 4 layers, embedding size 128, 4 heads and feed-forward size 512 (0.81 million parameters).
On the initial bAbI dataset, test accuracy rises within 200 updates to about 52\% and then slowly declines to 48.7\%
(Figure~\ref{fig:gptinit}b). The test loss falls to a minimum of 0.53 at about 2{,}500 updates and then grows to 0.62
(Figure~\ref{fig:gptinit}a) while the training loss keeps falling, which is the pattern of overfitting on top of a
shortcut.

\twofig{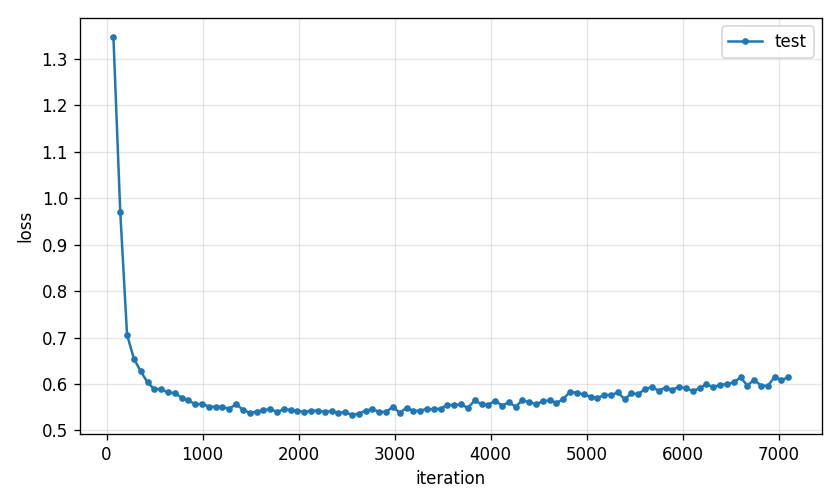}{test loss}{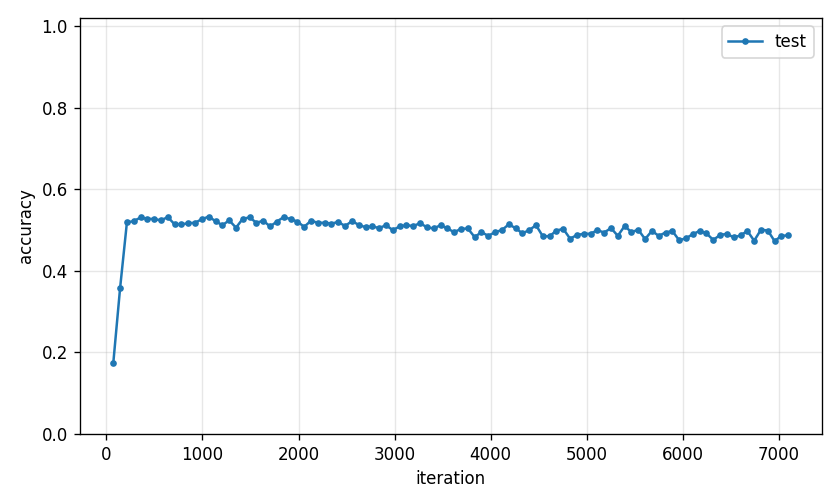}{test accuracy}{GPT, 0.81M parameters, initial bAbI dataset.}{fig:gptinit}

Table~\ref{tab:gptsizes} shows that the other sizes behave in the same way: from 0.36 to 2.14 million parameters the
accuracy on the initial dataset is 45--49\%.

\begin{table}[!htbp]
\centering\small
\begin{tabular}{@{}rrrrrr@{}}
\toprule
layers & embedding & feed-forward & parameters (M) & initial dataset (\%) & with auxiliary tasks (\%) \\
\midrule
4 & 96 & 256 & 0.36 & 49.2 & 100.0 \\
4 & 128 & 512 & 0.81 & 48.7 & 100.0 \\
8 & 128 & 512 & 1.60 & 46.8 & 95.8 \\
4 & 256 & 512 & 2.14 & 45.2 & 100.0 \\
\bottomrule
\end{tabular}
\caption{GPT test accuracy by model size (4 heads, 100 epochs). The parameter count is for the model trained on the
initial dataset; the vocabulary of the auxiliary runs is 7 tokens larger, which adds 3--9 thousand
parameters.}\label{tab:gptsizes}
\end{table}

With the auxiliary tasks (30{,}000 samples) the same model stays on the plateau of about 52\% for roughly 6{,}500
updates, and then accuracy rises, passing 90\% at about 13{,}900 updates and reaching about 100\% at 15{,}800
(Figure~\ref{fig:gptaux}a,b). The test loss follows it: a plateau near 0.54, then a decline to zero. The validation curves
by task (Figure~\ref{fig:gptaux}c,d) show that the loss of \task{context-graph} falls first (to about 0.1 after 3{,}000
updates, before accuracy has moved), \task{graph-question} improves sharply at about 8{,}500 updates, and
\task{context-question}, the target task, follows gradually and reaches 100\% at about 15{,}800 updates.

\fourfig{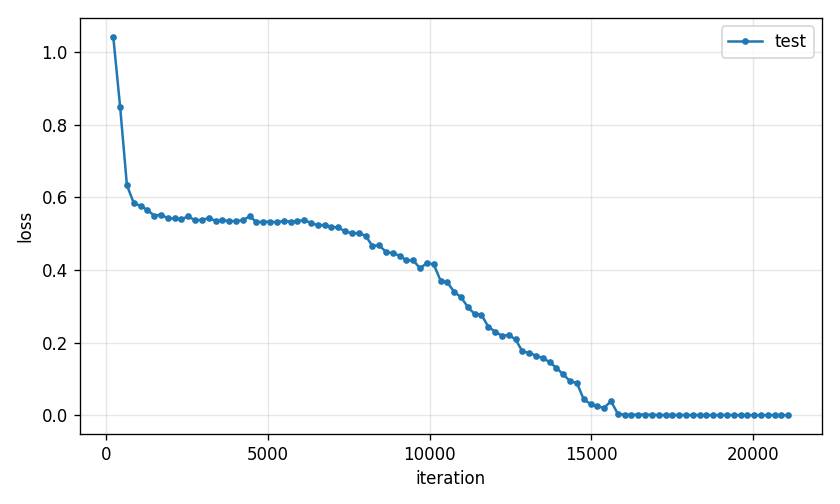}{test loss}{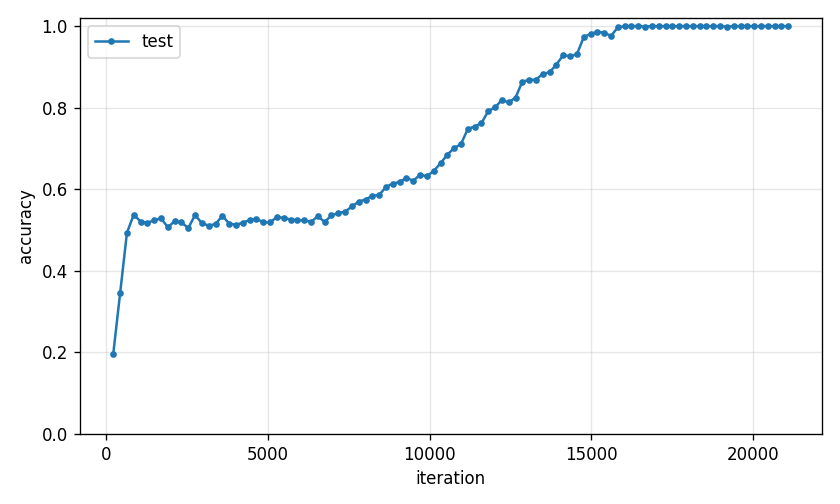}{test accuracy}%
{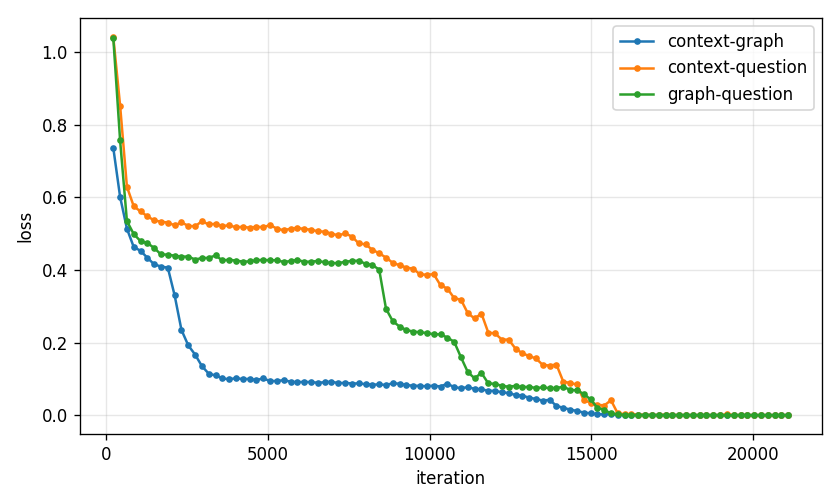}{validation loss by task}{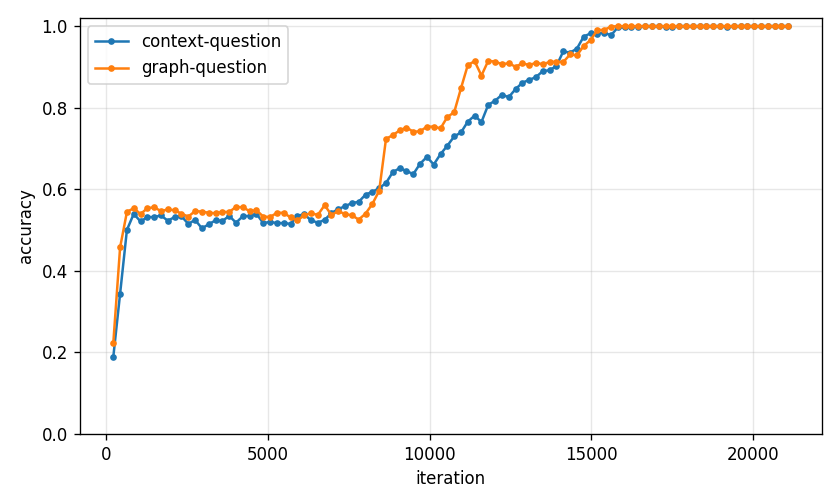}{validation accuracy by task}%
{GPT, 0.81M parameters, with auxiliary tasks.\label{fig:gptaux}}

Larger models do not help without auxiliary tasks, and the auxiliary tasks work at every tested size. The 8-layer model
is the only one that does not reach 100\% (95.8\%), and its errors are concentrated in long contexts
(Table~\ref{tab:diag}).

\subsection{LLaDA}
We consider first LLaDA with embedding size 96, 4 layers, 4 heads and feed-forward size 256 (0.45 million parameters).
On the initial bAbI dataset it stays at the shortcut level, with a final test accuracy of 51.6\%, and the test loss
stays near 0.6 without rising (Figure~\ref{fig:lladainit}).

\twofig{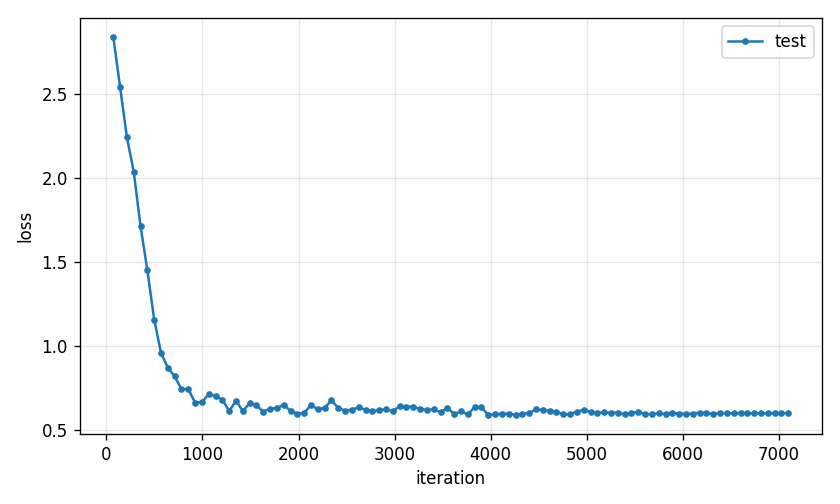}{test loss}{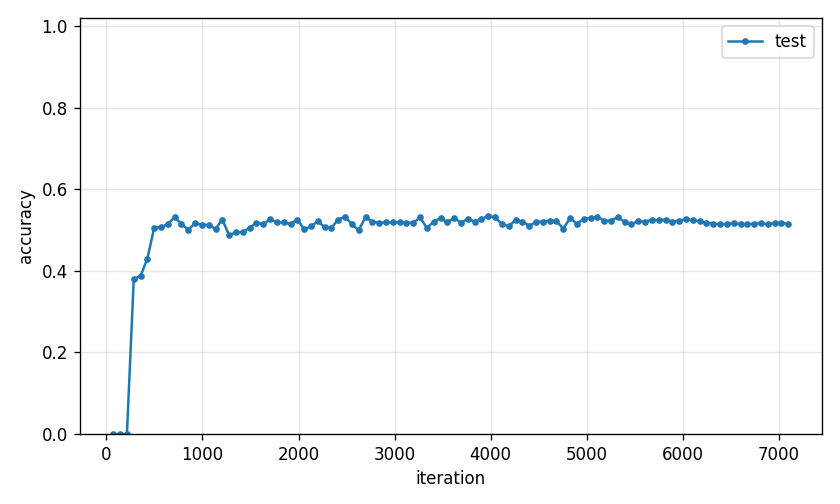}{test accuracy}{LLaDA, 0.45M parameters, initial bAbI dataset.}{fig:lladainit}

With the auxiliary tasks the accuracy has a plateau at about 52\% from about 1{,}500 to 12{,}300 updates, then jumps to
72\% within about 200 updates, and rises slowly to 91.4\% at the end (Figure~\ref{fig:lladaaux}a,b). The loss of
\task{context-graph} has a plateau at about 0.28 and falls at about 10{,}800 updates, shortly before the jump in
accuracy; \task{graph-question} and \task{context-question} reach their jump together (Figure~\ref{fig:lladaaux}c,d).
The validation accuracy is 100\% for \task{graph-question} and 91.5\% for \task{context-question}.

\fourfig{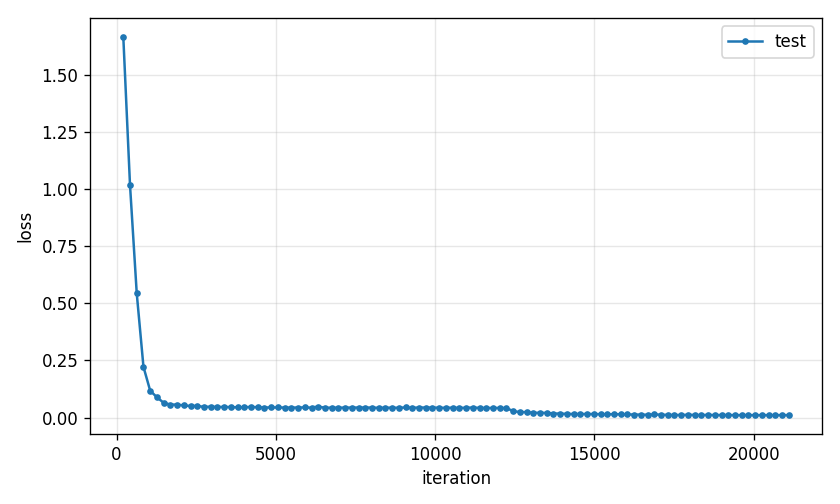}{test loss}{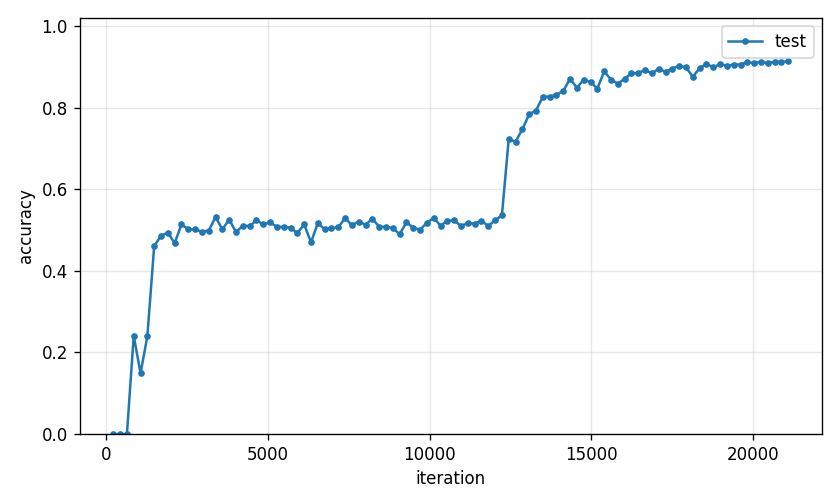}{test accuracy}%
{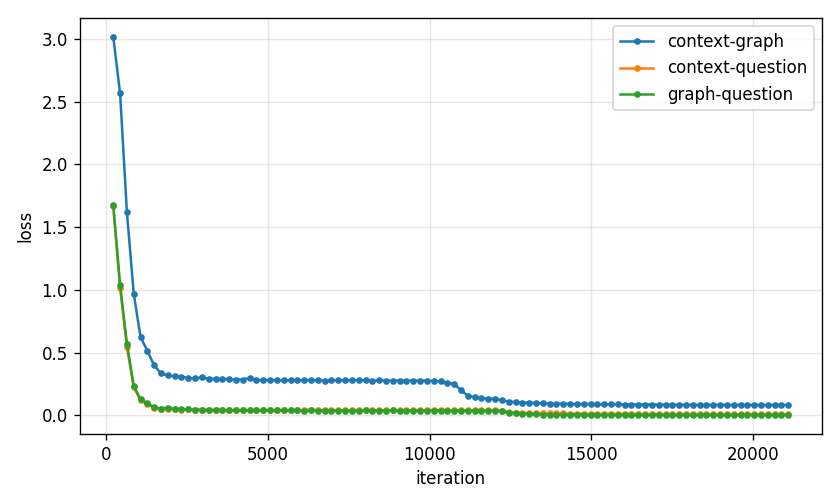}{validation loss by task}{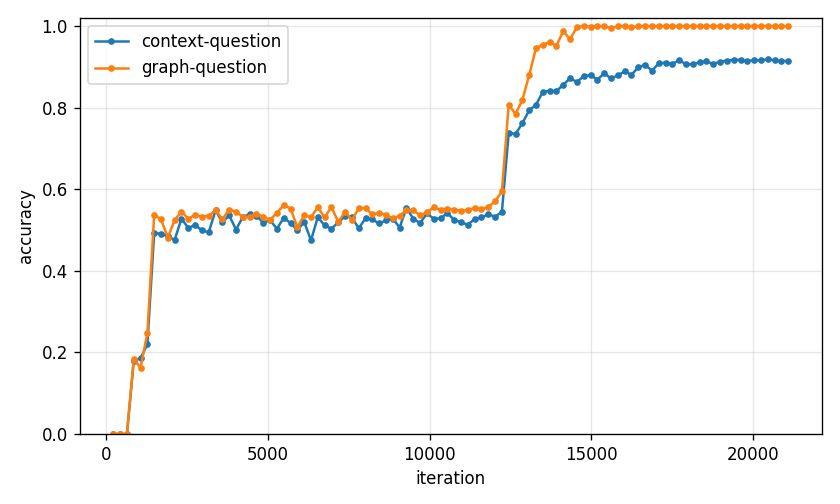}{validation accuracy by task}%
{LLaDA, 0.45M parameters, with auxiliary tasks.\label{fig:lladaaux}}

We now take LLaDA with a structure similar to the GPT model above: embedding size 128, 4 layers, 4 heads and
feed-forward size 512 (1.05 million parameters). Without any auxiliary task it learns the rule. After a plateau at about
52\% that lasts until about 3{,}000 updates, the test loss falls from 0.6 to nearly 0, and accuracy rises from 0.53 to
0.99 within about 1{,}000 updates; it ends at 99.7\% (Figure~\ref{fig:llada1}). With auxiliary tasks the same model ends
at 99.4\%, so there is nothing to gain in accuracy here. LLaDA with 0.66 million parameters (embedding size 128,
feed-forward size 256) also solves the task without auxiliary tasks (99.7\%, and 100.0\% with them).

\twofig{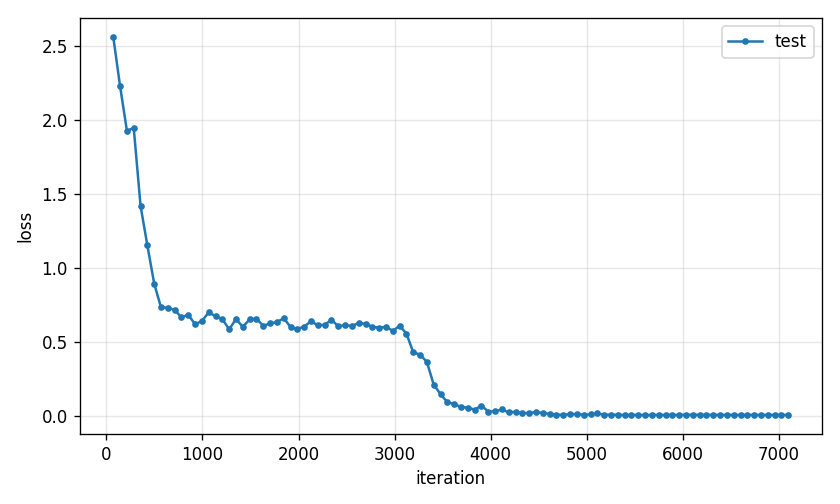}{test loss}{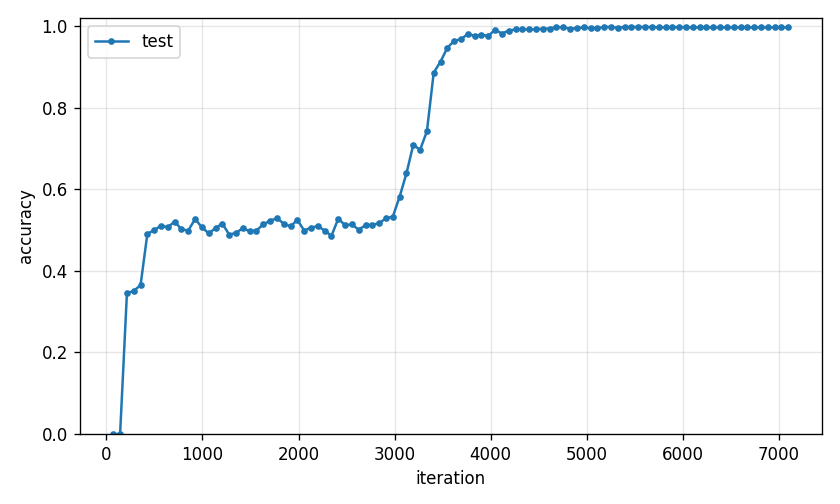}{test accuracy}{LLaDA, 1.05M parameters, initial bAbI dataset:
the model leaves the plateau without auxiliary tasks.}{fig:llada1}

Table~\ref{tab:lladasizes} summarizes all sizes. There are three regimes. Models with 0.66 and 1.05 million parameters
solve the task without help. Below that, at 0.45 million parameters, the model trained on the initial dataset is at the
shortcut level, and the auxiliary tasks bring it to 91.4\%. At 0.22 million parameters and below, even the auxiliary
tasks do not help within 100 epochs.

\begin{table}[!htbp]
\centering\small
\begin{tabular}{@{}rrrrrr@{}}
\toprule
layers & embedding & feed-forward & parameters (M) & initial dataset (\%) & with auxiliary tasks (\%) \\
\midrule
4 & 64 & 128 & 0.17 & 52.9 & 52.9 \\
2 & 96 & 256 & 0.22 & 52.8 & 51.7 \\
4 & 96 & 256 & 0.45 & 51.6 & 91.4 \\
4 & 128 & 256 & 0.66 & 99.7 & 100.0 \\
4 & 128 & 512 & 1.05 & 99.7 & 99.4 \\
\bottomrule
\end{tabular}
\caption{LLaDA test accuracy by model size (4 heads, 100 epochs). The vocabulary of the auxiliary runs is 7 tokens
larger (a difference of 0.4--0.9 thousand parameters).}\label{tab:lladasizes}
\end{table}

\subsection{Detecting the shortcut}\label{sec:diag}
To check what the plateaued models do, we compared their test predictions with the last-location rule
(Table~\ref{tab:diag}). A model that solves the task agrees with the rule on approximately 50\% of the questions, which
is the natural overlap. The plateaued LLaDA models agree with it on 85--89\%: they mostly copy the last location. The GPT
models trained on the initial dataset agree on 57--71\%, so they use the shortcut less exclusively, but their accuracy
falls with the length of the context in the same way, from about 68\% for contexts of two statements to 37--49\% for
ten.
\begin{table}[!htbp]
\centering\small
\begin{tabular}{@{}lrrrrrrr@{}}
\toprule
 & & agrees with & \multicolumn{5}{c}{accuracy by number of statements} \\
\cmidrule(l){4-8}
Model and training data & acc. & last location & 2 & 4 & 6 & 8 & 10 \\
\midrule
GPT 0.81M, initial & 48.7 & 66.2 & 68.0 & 47.5 & 44.5 & 35.0 & 48.5 \\
GPT 2.14M, initial & 45.2 & 56.7 & 67.0 & 44.5 & 38.0 & 39.5 & 37.0 \\
LLaDA 0.45M, initial & 51.6 & 84.9 & 70.5 & 51.0 & 47.0 & 42.0 & 47.5 \\
LLaDA 0.17M, auxiliary & 52.9 & 89.1 & 72.5 & 54.5 & 49.5 & 44.5 & 43.5 \\
\midrule
GPT 0.81M, auxiliary & 100.0 & 52.7 & 100.0 & 100.0 & 100.0 & 100.0 & 100.0 \\
GPT 1.60M, auxiliary & 95.8 & 52.2 & 100.0 & 100.0 & 98.0 & 94.5 & 86.5 \\
LLaDA 0.45M, auxiliary & 91.4 & 51.8 & 100.0 & 94.5 & 90.0 & 87.0 & 85.5 \\
LLaDA 1.05M, initial & 99.7 & 52.7 & 100.0 & 99.5 & 99.5 & 100.0 & 99.5 \\
\bottomrule
\end{tabular}
\caption{Test predictions against the shortcut rule (values in \%; 200 test questions per length). ``Initial'' and
``auxiliary'' denote the training set.}\label{tab:diag}
\end{table}

\subsection{The intermediate representation and explainability}\label{sec:explain}
A model trained with \task{context-graph} can be asked for its representation of a context. We asked the saved models
for the graph of every test context, and then answered the test question from the \emph{generated} graph instead of the
context (Table~\ref{tab:explain}). The graph is correct only if the whole block, with all persons in the right order, is
generated without error.
\begin{table}[!htbp]
\centering\small
\begin{tabular}{@{}lrrrr@{}}
\toprule
Model (with auxiliary tasks) & direct answer & exact graph & answer from own graph & consistent \\
\midrule
GPT 0.81M & 100.0 & 100.0 & 100.0 & 100.0 \\
LLaDA 0.45M & 91.2 & 46.8 & 84.2 & 86.7 \\
LLaDA 1.05M & 99.4 & 94.6 & 99.8 & 99.2 \\
\bottomrule
\end{tabular}
\caption{Graph generation and two-step answering on the 1{,}000 test contexts (\%). \emph{Consistent}: the direct answer
equals the place of the asked person in the generated graph. Direct answers here come from a re-implementation of the
decoder and differ by at most 0.2 points from the values in the other tables.}\label{tab:explain}
\end{table}

This is useful for explainability, also when the auxiliary tasks add no accuracy, as for the 1.05M LLaDA model. The
graph is a readable statement of what the model holds to be the current state: it can be compared edge by edge with the
context, errors can be localized to a person, and the answer can be derived from an inspectable intermediate. In the
0.45M LLaDA model the graph exposes a weakness that the accuracy alone hides: it answers 91\% of the questions directly,
but writes the complete graph correctly for fewer than half of the contexts. A caveat is essential. The graph is not part
of the computation of a direct answer, so agreement between the two does not prove that the model used this
representation internally. Only in two-step mode, where the answer is read from the generated graph, is the explanation
faithful by construction.

\subsection{GPT versus LLaDA}
The two models behave differently when the training data contain only the context, the question and the answer. GPT
with 0.36 to 2.14 million parameters never leaves the shortcut level, and growth in width or depth does not change this.
LLaDA with 0.66 and 1.05 million parameters learns the underlying rule without any auxiliary task, and the shortcut
problem appears for LLaDA only at about 0.45 million parameters and below. For a similar layer structure (4 layers,
embedding size 128, feed-forward size 512) GPT with 0.81 million parameters fails and LLaDA with 1.05 million parameters
succeeds. Between the two, LLaDA with a smaller feed-forward size (0.66 million parameters) also succeeds, and the GPT
model with a width of 256 and 2.14 million parameters still fails. So on this task a masked diffusion model is more
stable with respect to shortcut learning: in our runs it escapes the shortcut at a size about three times smaller than
the largest GPT that still showed it, and, at a similar structure, it escapes it where GPT does not. This supports the
hypothesis of Section~1 for this setting.

A further observation is that GPT overfits while following the shortcut: the test loss grows after its minimum at
about 2{,}500 updates (from 0.53 to a final 0.57--0.98, depending on size), so memorizing the training contexts and
following the last-location rule coexist. The logged LLaDA test loss on the initial dataset stays flat (about 0.6)
instead. Because the two losses are defined differently, we regard this as a difference worth further study, not as a
proof of stability.

\subsection{Why might LLaDA be more robust?}
A GPT model may discover that the answer is frequently the last location in the context: with causal attention, the
answer position follows the last statement, and the nearest location token is an easy target. When a diffusion model is
trained with masking of the \emph{whole} sequence, one context gives many different corrupted versions, and the model
must reconstruct different parts from different combinations of information. This creates several objectives per
example and may favour relations between entities, actions, locations and questions over positional correlations.
This argument does \emph{not} apply to our runs, which mask only the answer. There, the candidate explanations are
bidirectional attention, which lets every position read the whole context, including the question, in each layer;
reduced recency bias of diffusion-trained models~\citep{goel2026}; the random noise level, which presents the same
answer with different numbers of masked tokens; and the padded graph block in the auxiliary runs. Our experiments do
not separate these factors. Our main conclusion from the comparison is that, in this setting, diffusion-based training
changes the preference of the model from the statistically simpler shortcut toward the underlying rule.

\subsection{Effect of auxiliary tasks}
The auxiliary tasks with the intermediate graph representation of the context removed the shortcut level for both
models. GPT went from 45--49\% to 100\% in three of four sizes and to 95.8\% in the fourth. LLaDA with 0.45 million
parameters went from 51.6\% to 91.4\%. They help in the size range in which the model is capable of the rule but does
not find it on its own. For GPT this is the whole range we tried. For LLaDA it is the narrow range around 0.45 million
parameters; the smaller models were stuck with and without the auxiliary tasks, and the larger ones did not need them.
The tasks also give a readable intermediate state (Section~\ref{sec:explain}).

\subsection{Plateau and rise in the training dynamics}
All runs with a successful outcome share a pattern. Accuracy first rises within a few hundred updates to the level of
the shortcut, 50--54\%, then stays flat for thousands of updates while the loss is nearly constant, and then rises in a
second phase, abruptly in the LLaDA runs (from 0.53 to 0.99 in about 1{,}000 updates for the 1.05M model, from 0.54 to
0.72 in about 200 updates for the 0.45M model with auxiliary tasks) and more gradually in the GPT runs with auxiliary
tasks (from 6{,}500 to 15{,}800 updates). Plateau length depends on size. For GPT with auxiliary tasks, accuracy passes
60\% after about 7{,}000, 8{,}700 and 1{,}300 updates for 0.36M, 0.81M and 2.14M parameters. In LLaDA the exit from the
plateau happens at about 3{,}100 updates for the 1.05M model trained on the initial dataset, which is 44 epochs, and at
about 9{,}700 updates for the same model with auxiliary tasks, which is 46 epochs. For the 0.66M model the figures are
38 and 40 epochs. So the exit time is nearly the same in epochs, and the longer auxiliary dataset only makes the same
number of epochs take three times as many updates.

We offer three explanations. They are hypotheses consistent with our curves; we did not test them with probing,
ablation or repeated seeds.

\emph{(i) The shortcut is learned first and starves the learning of the rule.} The rule ``copy the last location'' is
simple, and it is learned within a few hundred updates in all runs, in agreement with the simplicity bias of gradient
descent~\citep{shah2020}. After that, it already solves more than half of the examples at a low loss, so these examples
give a weak gradient for any other solution, which is the situation described as gradient
starvation~\citep{pezeshki2021}. Only the remaining examples, where the last statement concerns another person, keep
pushing the model toward the rule, and this is a slow signal. The flat loss of about 0.54 for GPT and 0.6 for LLaDA is
the loss of this shortcut solution.

\emph{(ii) The rule is composed from parts that are built gradually, and the loss shows the result only when the parts
meet.} To follow the correct rule the network needs to find the statements about the asked person, compare their order
and copy the right place. Work on grokking and on induction heads shows that such mechanisms can strengthen gradually
while the loss changes little and that the accuracy then rises sharply~\citep{power2022,nanda2023,olsson2022}. The
abrupt rise in LLaDA and the fact that the exit from the plateau is the same in epochs for datasets of different size
agree with such a transition, which we expect to depend on the number of passes through the contexts.

\emph{(iii) The auxiliary tasks provide denser supervision of the state, which is what the transition needs.}
\task{context-graph} supervises the latest location of every person, about three facts per context instead of one
answer, and it is learned earlier than the question: its loss has already fallen before accuracy moves (after about
3{,}000 updates for GPT and about 1{,}700 for LLaDA). \task{graph-question} reduces the question to the reading of a
single line that starts with the person's name. As noted in Section~\ref{sec:data}, the last line of the graph gives the
shortcut answer, so the shortcut is available in this task as well; this is why its validation accuracy has the same
plateau at about 55\%. The skills are shared: in LLaDA the accuracy of \task{graph-question} and \task{context-question}
jumps at the same update (about 12{,}400), and in GPT \task{graph-question} jumps at about 8{,}500 updates and is ahead
of \task{context-question} afterwards (about 0.9 against 0.73 at 11{,}000 updates). This is consistent with the idea
that the model builds one mechanism, ``find the line or statement about this person and read its place'', first for the
easier format and then uses it for the context. Because the auxiliary tasks teach this mechanism with an additional
signal, a smaller model, which cannot find it from the answer alone, can reach it. For the smallest LLaDA models the
capacity or the number of updates may simply be too low, since they did not leave the plateau within 100 epochs.

\subsection{Scope of the results}
The conclusions above hold under the conditions of our experiments, and several of them should be checked further.
Every configuration was trained once, with one seed, and runs near a sharp transition can change with the seed. We used
one synthetic task with a small vocabulary and templated statements, and the test set comes from the same distribution;
we did not test new names, longer contexts or other templates. The graph is built by a rule that relies on the
templates of the task. The two pipelines differ in more than the training objective (Table~\ref{tab:hyper}), so the
comparison is between two pipelines, and hyperparameters were not tuned for either. Finally, the auxiliary dataset is
three times larger, so at an equal number of epochs it gives three times as many updates. The exit times in epochs and an
unfinished extended run of the 8-layer GPT on the initial dataset (stopped at 230 of 300 epochs, with test accuracy
between 44\% and 52\%) suggest that more updates alone do not remove the shortcut, but a controlled comparison with
matched updates remains to be done. All values are from the last epoch; test curves were monitored but not used to
select epochs.

\section{Conclusion}\label{sec:conclusion}
We studied auxiliary tasks against shortcut learning in small autoregressive and diffusion language models on the first
bAbI task, where a rule that copies the last location is correct for close to 50\% of the test questions. Without
auxiliary tasks, GPT models of 0.36--2.14 million parameters stayed at 45--49\% accuracy, while LLaDA models of 0.66 and
1.05 million parameters learned the underlying rule (99.7\%). Shortcut learning appeared in LLaDA only for models of 0.45
million parameters, so LLaDA is more stable with respect to shortcut learning. For LLaDA it was often enough to increase
the size of the model, whereas for GPT a larger model did not help and the auxiliary tasks did. An auxiliary task that
builds an intermediate graph of the latest actual facts, omitting outdated ones, and a task that answers from this graph
brought GPT to 95.8--100\% and LLaDA of 0.45 million parameters from 51.6\% to 91.4\%, and they also give a graph that
can be inspected. The training curves have a long plateau at the shortcut level followed by a rise, which we explain as
a combination of an early shortcut that starves the gradient of the rule, gradual construction of a state-tracking
mechanism, and the denser supervision of the state by the auxiliary tasks. Next steps are runs with several seeds and
matched update budgets, matched architectures, out-of-distribution test sets, tasks with multipartite graphs, probing of
the claimed mechanism, and diffusion-specific methods such as structure-aware masking and supervision of intermediate
denoising states.

\FloatBarrier
\newpage
\bibliographystyle{unsrtnat}
\bibliography{references}

\end{document}